\documentclass[letterpaper]{article} 
\usepackage{aaai2027}  

\usepackage[hyphens]{url}  
\usepackage{graphicx} 
\usepackage{amsmath}
\usepackage{amssymb}

\usepackage{natbib}  
\usepackage{caption} 
\usepackage{algorithm}
\usepackage{algorithmic}

\usepackage{newfloat}
\usepackage{amsmath}
\usepackage{listings}
\DeclareCaptionStyle{ruled}{labelfont=normalfont,labelsep=colon,strut=off} 
\floatstyle{ruled}
\newfloat{listing}{tb}{lst}{}
\floatname{listing}{Listing}

\usepackage{booktabs}

\title{Beyond Class Balance: Concept-Aware Coreset Selection for Object Detection}
\author{
    Zhaoyang Wang\textsuperscript{\rm 1,2},
    Haiyong Chen\textsuperscript{\rm 1}\corresponding,
    Binyi Su\textsuperscript{\rm 1},
    Yining Wang\textsuperscript{\rm 1},
    Dongying Li\textsuperscript{\rm 1},
    Xinwei Lyu\textsuperscript{\rm 1}
}
\affiliations{
    \textsuperscript{\rm 1} School of Artificial Intelligence and Data Science, Hebei University of Technology, Tianjin, China\\
    \textsuperscript{\rm 2} LUT University, Lappeenranta, Finland\\
    
    202212801010@stu.hebut.edu.cn,
    haiyong.chen@hebut.edu.cn,
    leo.subinyi@gmail.com,
    202412801005@stu.hebut.edu.cn,
    202312801005@stu.hebut.edu.cn,
    202212801004@stu.hebut.edu.cn

}

\begin{document}

\maketitle

\begin{abstract}
Training object detectors on large-scale datasets incurs substantial computational and storage costs. Coreset selection reduces these costs by identifying compact subsets that retain most of the full dataset's utility. However, many existing methods emphasize image-level representativeness or class balance, providing limited control over intra-class variations in appearance, viewpoint, scale, context, frequency, and learning difficulty. We propose \textbf{ConCore}, a concept-aware coreset selection framework that preserves informative intra-class structure under limited image budgets. ConCore uses a frozen visual foundation model to extract object-level representations and discovers concepts independently within each class. A normalized participation ratio (NPR) captures class-specific intrinsic feature dimensionality to determine concept granularity, while frequency-normalized concept difficulty (FNCD) identifies concepts that are disproportionately difficult relative to their frequency. ConCore first selects a compact subset to maximize concept coverage, then allocates the remaining budget to images yielding the largest marginal reduction in difficulty-weighted residual concept risk. This diminishing-returns objective prioritizes difficult and underrepresented concepts while suppressing redundancy, without manually tuned trade-off weights. Experiments across datasets, budgets, and detector architectures show that ConCore consistently outperforms random sampling, class-balanced selection, and existing coreset methods, particularly under small budgets.

\end{abstract}


\section{Introduction}
Modern object detectors increasingly depend on large-scale, densely annotated datasets, whose computational, storage, and maintenance costs become substantial when models are repeatedly trained across architectures, hyperparameters, and deployment settings \cite{wang2026fdda}. Coreset selection mitigates these costs by constructing a compact subset of real samples that preserves most of the dataset's utility \cite{moser2025coreset,killamsetty2021gradmatch}. Because the subset can be reused across training runs, coreset selection provides a data-side efficiency gain complementary to model compression and training acceleration.

\begin{figure}[t]
    \centering
    \includegraphics[width=\columnwidth]{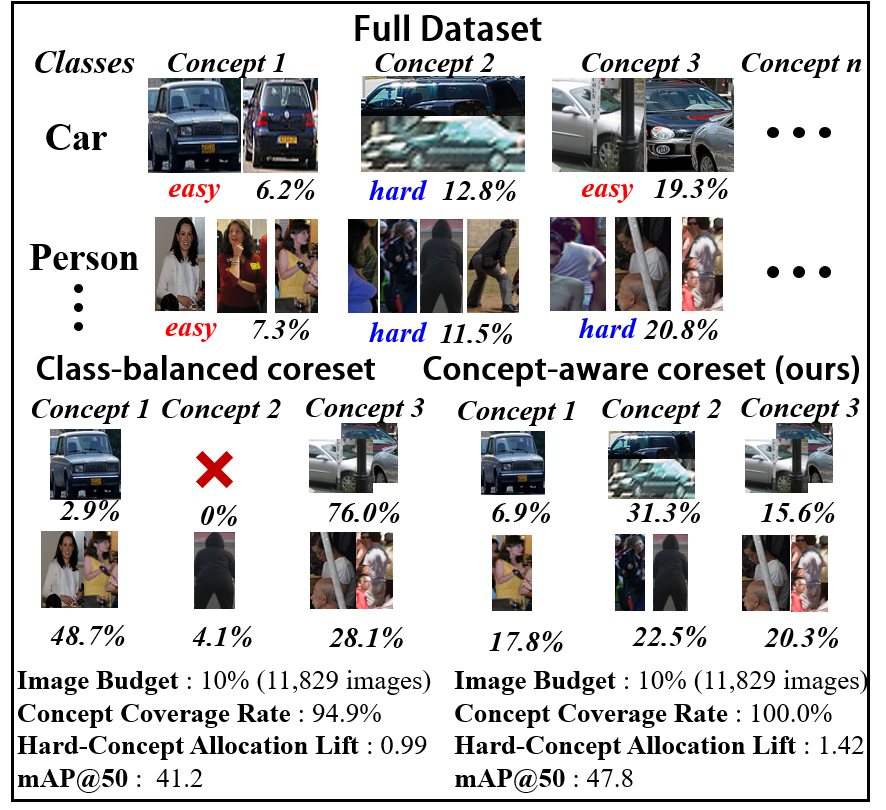}
    \caption{Class-balanced coresets may still be dominated by frequent concepts and omit infrequent or difficult modes. ConCore discovers class-conditional concepts, prioritizes their coverage, and allocates the remaining image budget according to their frequency-normalized difficulty.}
    \label{fig:motivation}
\end{figure}

Coreset selection for object detection remains underexplored because, unlike image classification, each image may contain multiple instances from different classes. This creates a granularity mismatch between image-level selection budgets and instance-level information. Existing methods either average same-class instance features into class-specific image representations \cite{csod}, compressing intra-class diversity, or use foundation-model features to select images covering target classes under an annotation budget \cite{ofds}. While OFDS captures intra-class diversity, it targets annotation efficiency rather than training-set compression under an image budget.

Class balance alone is insufficient because instances of the same class can differ markedly in appearance, viewpoint, scale, pose, occlusion, and context, forming hidden strata within the class \cite{sohoni2020subclass}. Since visual foundation models organize semantically and visually similar regions in transferable embedding spaces \cite{dinov3,clip,dinov2,siglip2}, we define a visual concept as a compact, recurring pattern in a class-conditional object embedding space. Clustering object-level features thus captures coherent intra-class variation without treating clusters as predefined human categories. These concepts may differ substantially in frequency and learning difficulty even under class-balanced selection. As shown in Fig.~\ref{fig:motivation}, under the same 10\% COCO image budget, class-balanced selection omits the difficult second car concept and assigns 76.0\% of the retained car instances to the easy third concept. It achieves a concept coverage rate of 94.9\%, an HCAL of 0.99, and an $\mathrm{mAP}_{50}$ of 41.2. In contrast, ConCore reaches 100.0\% CCR, 1.42 HCAL, and 47.8 $\mathrm{mAP}_{50}$.

Preserving intra-class structure raises three challenges. First, classes differ in intrinsic feature complexity, so a fixed cluster count cannot capture concepts at an appropriate granularity. Second, frequency confounds difficulty: frequent concepts dominate aggregate estimates, obscuring those that are intrinsically hard. Third, concept-level priorities must be converted into image-level decisions because each image may contain multiple concepts. Combining coverage, difficulty, and redundancy through weighted terms further introduces budget-sensitive hyperparameters. An effective solution should therefore infer concept granularity from data, normalize difficulty for frequency, and allocate the image budget without manually tuning these trade-offs.

To address these challenges, we propose \textbf{ConCore}, a concept-aware coreset selection framework for object detection. ConCore extracts object-level representations from ground-truth regions using a frozen visual foundation model and discovers concepts separately within each class. Rather than fixing the concept count across classes, it applies principal component analysis and computes a normalized participation ratio (NPR) from each class-specific eigenspectrum to adapt concept granularity to intrinsic feature dimensionality. We further introduce frequency-normalized concept difficulty (FNCD) to identify concepts whose learning difficulty is disproportionately high relative to their frequency.

Given an image budget, ConCore first constructs a compact subset to maximize concept coverage, then greedily allocates the remaining budget to images yielding the largest marginal reduction in FNCD-weighted residual concept risk. As repeated coverage provides diminishing returns, the objective prioritizes difficult and underrepresented concepts while suppressing redundancy, without manually tuned trade-off weights. Conditioned on the initial coverage subset, the residual-budget utility is monotone submodular under a cardinality constraint, enabling efficient greedy optimization.

We evaluate ConCore on COCO with YOLO11s under budgets from 1\% to 25\%. At matched image budgets, ConCore consistently outperforms random, class-balanced, geometry-based, and detection-specific coreset baselines. At a 1\% budget, it improves $\mathrm{mAP}_{50}$ by 9.9 points over the strongest external baseline. Ablations show that concept coverage accounts for most of the gains, while difficulty-aware allocation provides additional improvements when the budget permits. Our contributions are:

\begin{itemize}
\item We reveal intra-class concept imbalance as an overlooked failure mode: class-balanced coresets can still omit informative, infrequent, or difficult visual modes.

\item We introduce adaptive class-conditional concept modeling, using NPR to match granularity to class-specific feature complexity and FNCD to identify concepts that are disproportionately difficult relative to their frequency.

\item We formulate ConCore as two-stage image-level selection: a compact concept-covering initialization followed by greedy reduction of FNCD-weighted residual concept risk. The residual-budget utility is monotone submodular, enabling efficient optimization without manually tuned trade-off weights.

\item Across multiple datasets, budgets, and detector architectures, ConCore consistently outperforms random, class-balanced, geometry-based, and detection-specific baselines, especially under limited budgets.
\end{itemize}

\section{Related Work}
\subsection{Dataset Compression}
Dataset compression constructs a compact training surrogate that preserves most of the full dataset's predictive utility, reducing repeated training costs across architectures and hyperparameters. Coreset selection retains real samples such that subset training approximates full-data training \cite{moser2025coreset,mirzasoleiman2020craig,guo2022deepcore}. It overlaps with dataset pruning, but coreset methods typically preserve data distribution, geometry, or optimization behavior, whereas pruning removes redundant or low-utility samples using training dynamics or importance scores \cite{paul2021deep,ICLR2025_7d848891}. Dataset distillation optimizes synthetic samples \cite{wang2018dataset}, while active learning selects unlabeled samples to reduce annotation costs \cite{sener2018active,ofds,wang2026fudu}. We instead select images from annotated datasets to reduce training costs under a fixed budget.

\begin{figure*}[t]
    \centering
    \includegraphics[width=\textwidth]{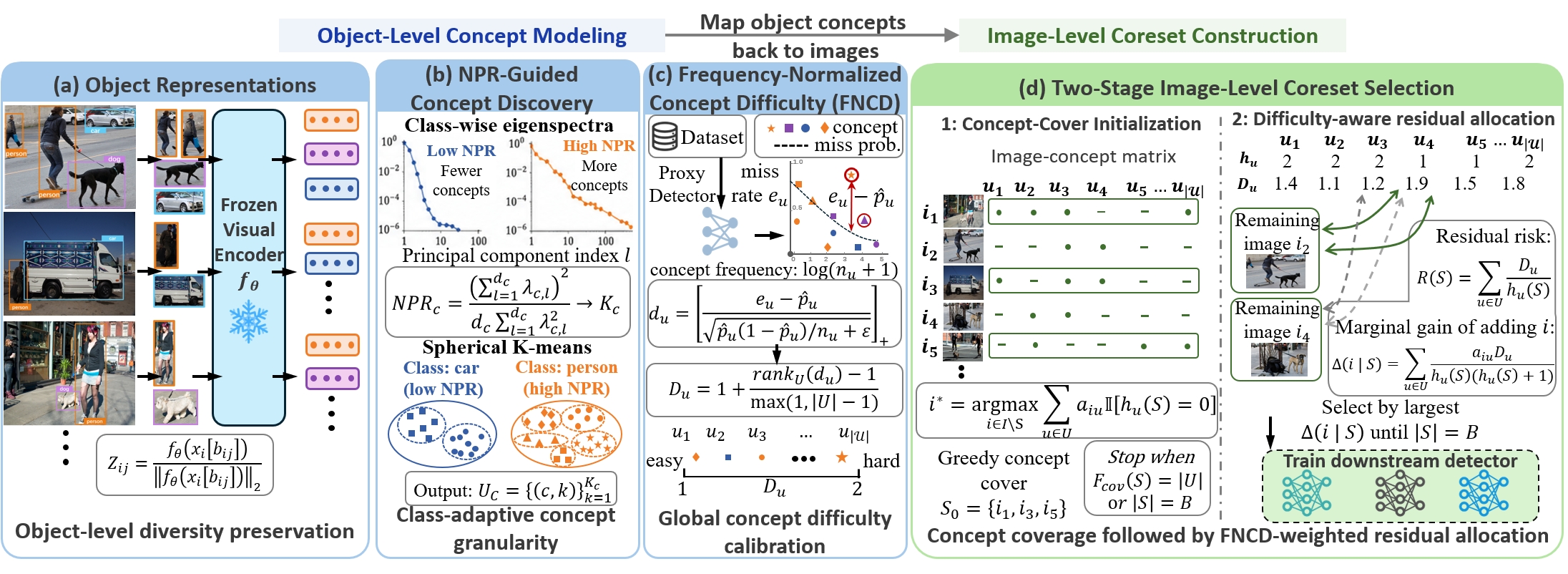}
    \caption{Overview of ConCore, including object-level concept discovery, FNCD estimation, and image-level coreset selection.}
    \label{fig:framework}
\end{figure*}

\subsection{Coreset Selection for Object Detection}
Coreset methods typically exploit feature geometry, optimization behavior, or sample importance. Geometry-based methods promote coverage and diversity through clustering, $k$-center selection, or submodular objectives \cite{sener2018active,xia2023moderate,Griffin_2026_WACV}; optimization-aware methods such as CRAIG, Grad-Match, and GLISTER approximate full-data optimization with weighted subsets \cite{mirzasoleiman2020craig,killamsetty2021gradmatch,killamsetty2021glister}; and importance-based methods use loss, gradients, prediction errors, or training dynamics \cite{paul2021deep,ICLR2025_7d848891}. CCS, ${D}^{2}$ Pruning, and class-proportional selection further couple coverage with sample- or class-dependent difficulty \cite{zheng2023coverage,maharana2024d2}, while task-specific variants incorporate mask geometry, class imbalance, or spatial context \cite{11375472,dai2025trainingfree,Zhang_2026_CVPR}. Nevertheless, most methods target single-label classification or represent each image as a single unit.

Object detection instead imposes an image-level budget on information distributed across multiple instances and classes. CSOD averages same-class ground-truth RoI features within each image and applies submodular selection \cite{csod}, but this aggregation can collapse heterogeneous instances into a single representation. OFDS clusters foundation-model object features within each class and selects unlabeled images under an annotation budget \cite{ofds}; although it captures intra-class diversity, it targets annotation efficiency rather than training-set compression. ConCore selects from an annotated dataset under an image budget, adapting class-conditional concept granularity to intrinsic feature geometry and allocating images according to concept coverage and frequency-normalized difficulty.

\section{Methodology}
\subsection{Problem Formulation and Overview}
Let
\begin{equation}
\mathcal{D}
=
\left\{
\left(x_i,\mathcal{Y}_i\right)
\right\}_{i=1}^{N},
\qquad
\mathcal{Y}_i
=
\left\{
\left(b_{ij},y_{ij}\right)
\right\}_{j=1}^{M_i},
\end{equation}
denote an annotated object detection dataset, where $x_i$ contains $M_i$ object instances, and $b_{ij}\in\mathbb{R}^{4}$ and $y_{ij}\in\{1,\ldots,C\}$ are the bounding box and class label of its $j$-th instance. The dataset contains $M=\sum_{i=1}^{N}M_i$ instances in total. Given a selection ratio $r\in(0,1]$, the image budget is

\begin{equation}
B(r)=\left\lfloor rN\right\rfloor.
\end{equation}

Let $\mathcal{I}=\{1,\ldots,N\}$ denote the image index set. The goal is to select a high-value subset $\mathcal{S}\subseteq\mathcal{I}$ satisfying $|\mathcal{S}|\leq B(r)$, which induces the training set

\begin{equation}
\mathcal{D}_{\mathcal{S}}
=
\left\{
\left(x_i,\mathcal{Y}_i\right)
\mid i\in\mathcal{S}
\right\}.
\end{equation}

For a detector-training procedure $\mathcal{A}$, let $\theta_{\mathcal{S}}=\mathcal{A}(\mathcal{D}_{\mathcal{S}})$. The ideal coreset is defined as

\begin{equation}
    \mathcal{S}^{\star}
    \in
    \operatorname*{arg\,min}_{
        \mathcal{S}\subseteq\mathcal{I},
        \,|\mathcal{S}|\leq B(r)
    }
    \mathcal{R}_{\mathrm{val}}
    \left(\theta_{\mathcal{S}}\right),
    \label{eq:ideal_coreset}
\end{equation}

where $\mathcal{R}_{\mathrm{val}}$ denotes the downstream detection risk. The goal is to approximate the performance of the full-data detector, $\theta_{\mathcal{D}}=\mathcal{A}(\mathcal{D})$, using substantially fewer images.

Object detection creates a mismatch between the selection and information units: budgets apply to images, whereas supervision resides in instances. Selecting an image retains all its objects, which may span multiple categories and heterogeneous visual modes. Effective coreset selection must therefore identify high-value images while preserving informative object-level structure under an image-level budget.

As illustrated in Fig.~\ref{fig:framework}, ConCore addresses this challenge through three components. First, it extracts annotated object-region representations using a frozen visual foundation model and discovers concepts independently within each category. A normalized participation ratio (NPR) adapts concept granularity to the intrinsic geometry of each class-specific feature distribution, and the resulting instance-level assignments are mapped to an image--concept incidence structure. Second, frequency-normalized concept difficulty (FNCD) identifies concepts that remain disproportionately difficult after accounting for empirical frequency, preventing frequent concepts from dominating while reducing the influence of unreliable low-frequency statistics. Finally, under a fixed image budget, ConCore greedily covers concepts until full coverage or budget exhaustion, then allocates any remaining budget to images yielding the largest marginal reduction in FNCD-weighted residual concept risk. The resulting diminishing returns prioritize difficult and underrepresented concepts while suppressing redundancy, without manually tuned trade-off coefficients.

\subsection{Adaptive Class-Conditional Concept Discovery}
Class labels capture semantic categories but not their heterogeneous visual modes. Class-level selection may therefore overrepresent frequent appearances while omitting visually distinct ones. ConCore instead discovers class-conditional concepts before image selection. We operationally define a concept as a compact, recurring group of same-class object instances in the representation space, rather than a predefined human-interpretable category.

\subsubsection{Object representations.}
As illustrated in Fig.~\ref{fig:framework}(a), each annotated object region is independently encoded by a frozen visual foundation model. We use DINOv3 ViT-B/16 with mean-pooled patch tokens, excluding the class token, to obtain 768-dimensional detector-independent object representations. For an object \(x_{ij}\) with bounding box \(b_{ij}\), its normalized representation $z_{ij}$ is
\begin{equation}
\mathbf{z}_{ij}
=
\frac{
f_{\theta}\!\left(x_i[b_{ij}]\right)
}{
\left\|f_{\theta}\!\left(x_i[b_{ij}]\right)\right\|_2
},
\qquad
\mathcal{Z}_c
=
\left\{
\mathbf{z}_{ij}\mid y_{ij}=c
\right\},
\label{eq:object_features}
\end{equation}
where \(f_{\theta}\) is the frozen encoder, \(x_i[b_{ij}]\) denotes the object region specified by \(b_{ij}\), and \(\mathcal{Z}_c\) is the set of normalized object features belonging to class \(c\). Let \(N_c=|\mathcal{Z}_c|\) and \(D\) denote the number of class-\(c\) instances and the feature dimension, respectively.

\subsubsection{NPR-guided concept discovery.}
The number of concepts should vary across classes because intra-class visual complexity differs substantially. A fixed cluster count may under-partition complex classes while over-fragmenting simpler ones. As shown in Fig.~\ref{fig:framework}(b), ConCore estimates class-specific feature complexity using the normalized participation ratio (NPR) and adapts the concept granularity accordingly.

\begin{equation}
\operatorname{NPR}_c
=
\frac{
\left(\sum_{\ell=1}^{d_c}\lambda_{c,\ell}\right)^2
}{
d_c\sum_{\ell=1}^{d_c}\lambda_{c,\ell}^{2}
}.
\end{equation}

Here, $d_c=\min(D,N_c-1)$ and $\lambda_{c,\ell}$ denotes the $\ell$-th eigenvalue of the class-wise covariance matrix. NPR characterizes normalized effective feature dimensionality rather than the true number of clusters. Concentrated spectra favor fewer prototypes, whereas richer feature variation motivates finer partitions. To obtain a class-specific concept count, we convert each NPR value into its percentile rank

\begin{equation}
q_c
=
\frac{
\operatorname{rank}(\operatorname{NPR}_c)-1
}{
C-1
},
\qquad q_c\in[0,1],
\label{eq:npr_quantile}
\end{equation}
where NPR values are ranked in ascending order with average ranks for ties. We then set

\begin{equation}
K_c
=
\min\!\left\{
N_c,\,
\operatorname{round}
\left(
k_{\min}+q_c(k_{\max}-k_{\min})
\right)
\right\}.
\end{equation}

Thus, geometrically simpler and more complex classes receive approximately \(k_{\min}\) and \(k_{\max}\) concepts, respectively. The percentile-based mapping reduces sensitivity to skewed NPR distributions and extreme values, while \(K_c\leq N_c\) prevents more clusters than available instances.

Finally, spherical \(k\)-means partitions \(\mathcal{Z}_c\) into \(K_c\) groups using cosine similarity. Given the normalized centroid \(\boldsymbol{\mu}_{c,k}\) of cluster \(k\), object \(o_{ij}\) is assigned by

\begin{equation}
\pi(o_{ij})
=
\left(
c,\,
\arg\max_{1\leq k\leq K_c}
\mathbf{z}_{ij}^{\top}\boldsymbol{\mu}_{c,k}
\right),
\qquad c=y_{ij}.
\end{equation}

Each pair \(u=(c,k)\) defines a visual concept, preserving coherent intra-class structure without crossing semantic class boundaries. These assignments are subsequently used to estimate concept-level errors and FNCD scores.

\subsection{Frequency-Normalized Concept Difficulty}
Concept coverage alone is insufficient for allocating the remaining image budget. Because images may contain instances from multiple concepts, exact concept-wise balancing is difficult under image-level selection and may be undesirable: some concepts require few examples, whereas others need substantially more data. ConCore therefore introduces FNCD to identify concepts that should receive additional images, as illustrated in Fig.~\ref{fig:framework}(c).

We estimate the difficulty of the concept using a fixed proxy detector. A ground-truth object \(o_{ij}\) is considered missed if no one-to-one same-class prediction satisfies the prescribed confidence and IoU thresholds. Let \(m_{ij}\in\{0,1\}\) denote its miss indicator. For concept $u$, the number of missed instances $M_u$ and the missed rate $e_u$ are

\begin{equation}
M_u
=
\sum_{o_{ij}:\pi(o_{ij})=u}m_{ij},
\qquad
e_u=\frac{M_u}{n_u},
\label{eq:concept_miss_rate}
\end{equation}
where \(n_u\) is the number of instances assigned to \(u\), and \(e_u\) is its empirical miss rate. We model \(M_u\) as \(\operatorname{Binomial}(n_u,p_u)\), where the expected miss probability satisfies

\begin{equation}
\operatorname{logit}(p_u)
=
\alpha_{c(u)}
+
\beta\log(n_u+1).
\end{equation}
Here, $\alpha_{c(u)}$ captures class-specific difficulty, while the shared slope $\beta$ pools frequency information across classes, improving estimation stability for classes with few concepts. Both are jointly estimated over all concepts by maximizing the binomial likelihood. The fitted miss probability is \(\widehat p_u=\sigma(\widehat\alpha_{c(u)} +\widehat\beta\log(n_u+1))\), where \(\sigma(t)=(1+\exp(-t))^{-1}\). We define FNCD as the positive standardized deviation from this expectation:

\begin{equation}
d_u^{\mathrm{FNCD}}
=
\left[
\frac{e_u-\widehat p_u}
{\sqrt{\widehat p_u(1-\widehat p_u)/n_u+\varepsilon}}
\right]_+,
\label{eq:fncd}
\end{equation}
where \([z]_+=\max(0,z)\) and \(\varepsilon\) ensures numerical stability. The numerator measures the excess miss rate, while the denominator accounts for binomial uncertainty. Thus, a larger \(d_u^{\mathrm{FNCD}}\in[0,\infty)\) indicates stronger evidence that concept $u$ is harder than expected given its class and frequency. To bound its influence while preserving global ordering, we convert \(d_u^{\mathrm{FNCD}}\) to a percentile rank over all concepts:

\begin{equation}
\widetilde d_u
=
\frac{
\operatorname{rank}_{\mathcal U}
\left(d_u^{\mathrm{FNCD}}\right)-1
}{
\max(1,|\mathcal U|-1)
},
\qquad
\widetilde d_u\in[0,1].
\end{equation}

Ranks are ascending with average ranks for ties; if all scores are equal, we set $\widetilde d_u=0$. The final weight is $D_u=1+\tilde{d}_u\in[1,2]$, preserving a base risk and limiting difficulty's influence to a factor of two at equal support, so that coverage deficits can outweigh high difficulty.

\subsection{Two-Stage Image-Level Coreset Selection}
Concept assignments and FNCD scores are defined at the object and concept levels, whereas the selection budget applies to images. ConCore resolves this mismatch by first constructing a compact concept cover and then allocating the remaining budget to reduce FNCD-weighted residual concept risk.

\subsubsection{Concept-Cover Initialization.}
We map object-level assignments back to their source images. For image \(i\) and concept \(u\), define
\begin{equation}
a_{iu}
=
\mathbb{I}\left[
\exists\, o_{ij}\in x_i
\text{ such that }
\pi(o_{ij})=u
\right],
\label{eq:image_concept_incidence}
\end{equation}

where \(a_{iu}=1\) if image \(i\) contains at least one instance assigned to concept \(u\), and \(a_{iu}=0\) otherwise. For a selected image set \(S\subseteq\mathcal{I}\), the image-level support of concept \(u\) is

\begin{equation}
h_u(S)=\sum_{i\in S}a_{iu},
\label{eq:concept_support}
\end{equation}
which counts selected images containing $u$. Each image contributes once per present concept to avoid overcounting correlated instances within images. Instance frequency and errors enter FNCD, while all retained instances are used for downstream training.

Difficulty-driven selection alone may over-focus on some hard concepts while omitting other visual modes. We therefore define the concept-coverage utility as

\begin{equation}
F_{\mathrm{cov}}(S)
=
\sum_{u\in\mathcal{U}}
\min\{h_u(S),1\},
\label{eq:coverage_utility}
\end{equation}
where \(F_{\mathrm{cov}}(S)\) counts the number of concepts covered by \(S\). Starting from \(S=\varnothing\), at each iteration ConCore selects the next image
\begin{equation}
i^{*}=\arg\max_{i\in\mathcal{I}\setminus S}
\sum_{u\in\mathcal{U}}
a_{iu}\mathbb{I}[h_u(S)=0],
\end{equation}

where the objective counts concepts newly covered by image \(i\). Selection stops when all concepts are covered or \(|S|=B\). If the budget is exhausted first, the current subset is returned; otherwise, the resulting cover is denoted by \(S_0\). This stage uses a greedy covering heuristic rather than an exact minimum-cardinality set cover.

\subsubsection{Difficulty-aware residual allocation.}
Given $S_0$, ConCore allocates the remaining budget to difficult and underrepresented concepts. For $S\supseteq S_0$, define the residual concept risk as

\begin{equation}
R(S)=\sum_{u\in\mathcal{U}}
\frac{D_u}{h_u(S)},
\end{equation}

The reciprocal term imposes diminishing residual demand: additional support reduces concept risk, but with progressively smaller benefit. At each iteration, ConCore selects the image yielding the largest risk reduction:

\begin{equation}
i^{*} = \arg\max_{i\in\mathcal{I}\setminus S}
\sum_{u\in\mathcal{U}}
\frac{a_{iu}D_u}
{h_u(S)\bigl(h_u(S)+1\bigr)}.
\label{eq:greedy_risk_selection}
\end{equation}
which is the marginal reduction $R(S)-R(S\cup{i})$. Images containing high-FNCD concepts with limited support receive larger gains, whereas repeatedly covering well-represented concepts yields diminishing returns. The objective thus accounts for difficulty, underrepresentation, and redundancy without manually tuned trade-off coefficients.

Let \(A\subseteq\mathcal{I}\setminus S_0\) denote the images added after initialization, and define
\begin{equation}
g(A)=R(S_0)-R(S_0\cup A).
\label{eq:risk_reduction_utility}
\end{equation}

Since each concept-specific marginal gain $D_u/[h_u(h_u+1)]$ decreases with support, $g$ is normalized, monotone, and submodular. Under $|A|\leq B-|S_0|$, greedy maximization therefore achieves the standard \(1-1/e\) approximation guarantee relative to the optimal augmentation of \(S_0\).

\section{Experiments}
\subsection{Experimental Setup}
\subsubsection{Datasets and metrics.}
We evaluate ConCore on COCO 2017 and LVIS v1.0 \cite{MSCOCO,lvis} under image budgets $r\in\{1\%,5\%,10\%,25\%\}$. We report $\mathrm{mAP}_{50}$ and, on LVIS, $\mathrm{AP}_{r}$, $\mathrm{AP}_{c}$, and $\mathrm{AP}_{f}$ for rare, common, and frequent categories. To characterize the selected subsets, we also report concept coverage rate (CCR), defined as the fraction of valid concepts represented by the coreset, and hard-concept allocation lift (HCAL), which compares the image-level retention rate of the top 15\% FNCD concepts with the average retention rate over all concepts.

\subsubsection{Baselines and implementation details.}
We compare ConCore with Random and Class-Balanced selection, representative geometry- and difficulty-based methods k-Center, Moderate, and detection-oriented methods CSOD and OFDS. All methods select complete images under the same budget. We additionally construct ClassBalance and ClassCore: the former applies ConCore's two-stage procedure at the class level to isolate intra-class concept modeling, while the latter retains only concept-cover initialization.

Object representations are extracted from ground-truth regions using a frozen DINOv3 \cite{dinov3}. Concepts are discovered using NPR-guided spherical k-means with $k_{\min}=2$ and $k_{\max}=16$. Clusters containing fewer than $\tau=10$ instances are merged into the nearest valid cluster. FNCD is estimated using a YOLO11s proxy trained once on each dataset's full training split, then frozen and reused across budgets without initializing downstream detectors. All selection methods use identical detector initialization, training schedule, augmentation, and input resolution. Hyperparameters are determined on COCO at the 10\% budget. Results are averaged over three runs.

\begin{table*}[t]
\centering
{\small
\setlength{\tabcolsep}{1mm}
\begin{tabular}{@{}lccccccccccccc@{}}
\toprule
& \multicolumn{6}{c}{COCO 2017} & \multicolumn{7}{c}{LVIS v1.0} \\
\cmidrule(lr){2-7}\cmidrule(lr){8-14}
& \multicolumn{4}{c}{$\mathrm{mAP}_{50}$} & \multicolumn{2}{c}{Diagnostics at 10\%}
& \multicolumn{4}{c}{$\mathrm{mAP}_{50}$} & \multicolumn{3}{c}{Long-tail $\mathrm{mAP}_{50:95}$ at 10\%} \\
\cmidrule(lr){2-5}\cmidrule(lr){6-7}\cmidrule(lr){8-11}\cmidrule(lr){12-14}
Method & 1\% & 5\% & 10\% & 25\% & CCR & HCAL
& 1\% & 5\% & 10\% & 25\%
& $\mathrm{AP}_{r}$ & $\mathrm{AP}_{c}$ & $\mathrm{AP}_{f}$ \\
\midrule
Random & 28.9 & 37.2 & 40.8 & 46.6 & 93.8 & 1.02 & 11.4 & 20.2 & 27.7 & 32.1 & 3.1 & 11.6 & 14.1 \\
Class-Bal. & 27.7 & 36.9 & 41.2 & 44.4 & 94.9 & 0.99 & 9.6 & 18.9 & 30.4 & 31.3 & 2.6 & 11.0 & 13.8 \\
$k$-Center & 30.1 & 34.1 & 37.9 & 44.3 & 92.0 & 1.06 & 10.8 & 20.3 & 26.9 & 34.0 & 4.0 & 10.9 & 12.3 \\
Moderate & 28.7 & 36.3 & 39.8 & 45.8 & 95.7 & 1.00 & 7.2 & 21.1 & 29.8 & 33.2 & 3.4 & 12.5 & 13.0 \\
CSOD & 30.4 & 37.2 & 41.1 & 47.4 & 95.5 & 0.99 & 7.0 & 19.0 & 31.4 & 25.7 & 2.2 & 14.0 & 11.7 \\
OFDS & 29.5 & 34.7 & 40.0 & 46.7 & 97.8 & 0.97 & 11.1 & 19.7 &30.2 &  36.3 & 7.0 & 13.2 & 11.9 \\
\midrule
ClassCore & 38.8 & 40.2 & 43.0 & 49.6 & 100.0 & 0.97 & \textbf{18.8} &24.0  & 32.7 & 36.5 & 9.9 & 11.1 & \textbf{14.4} \\
\textbf{ConCore} & \textbf{40.3} & \textbf{45.7} & \textbf{47.8} & \textbf{54.7} & 100.0 & 1.42 & 18.6 & \textbf{24.4} & \textbf{33.5} & \textbf{38.6} & \textbf{12.6} & \textbf{14.3} & 13.8 \\
\midrule
Full data & \multicolumn{4}{c}{61.7} & 100.0 & 1.00
& \multicolumn{4}{c}{42.5} & 13.5 & 25.6 & 34.1 \\
\bottomrule
\end{tabular}
}
\caption{Comparison on COCO 2017 and LVIS v1.0 under different image budgets. CCR and HCAL are reported on COCO at the 10\% budget, while $\mathrm{mAP}_{r}$, $\mathrm{mAP}_{c}$, and $\mathrm{mAP}_{f}$ are reported on LVIS at the 10\% budget.}
\label{tab:main_results}
\end{table*}

\subsection{Main Results}
\subsubsection{Detection performance and subset diagnostics.}
Table~\ref{tab:main_results} compares $\mathrm{mAP}_{50}$ across different image budgets and reports subset diagnostics at the 10\% budget. ConCore achieves the best performance in most settings, with particularly large gains under small budgets. On COCO, ConCore improves $\mathrm{mAP}_{50}$ by 9.9, 8.5, 6.6, and 7.3 points over the strongest baseline at 1\%, 5\%, 10\%, and 25\% budgets, respectively. Its advantage over ClassCore in most settings demonstrates the benefit of difficulty-aware residual allocation beyond concept coverage. At the 10\% budget, ConCore also achieves the highest CCR and an HCAL above one, showing that concept-cover initialization preserves more visual concepts while residual allocation preferentially retains difficult ones. On LVIS, ConCore yields particularly clear improvements in rare-category $\mathrm{mAP}_{r}$, demonstrating its effectiveness when class-level and intra-class imbalance coexist. On COCO, concept-cover initialization requires 482 images, leaving the remaining budget for difficulty-aware allocation. On LVIS, full concept coverage requires 1,605 images; thus, Stage 2 is inactive at the 1\% budget.

\begin{figure}[t]
    \centering
    \includegraphics[width=\columnwidth]{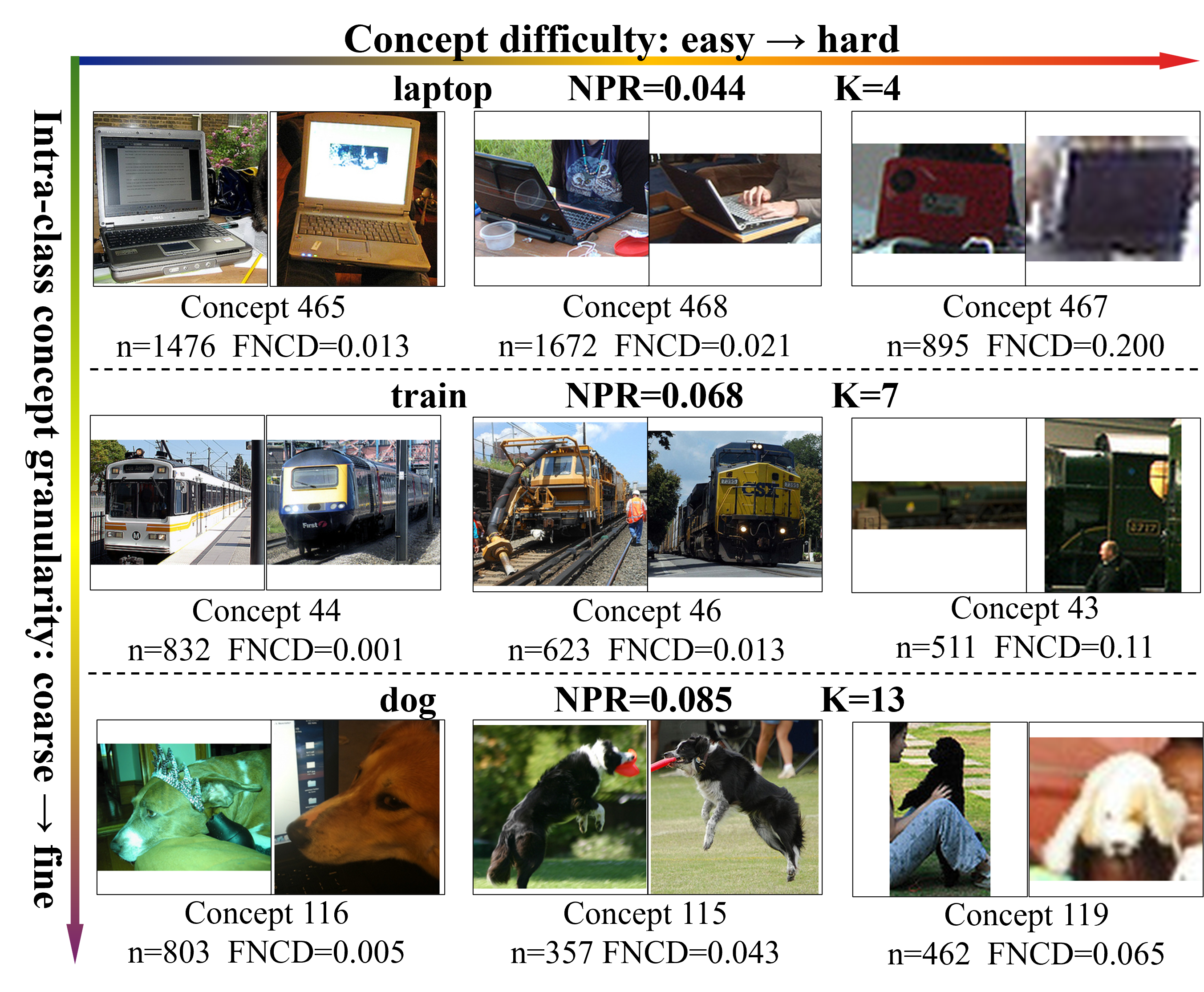}
    \caption{Qualitative visualization of concept granularity and difficulty on COCO 2017.}
    \label{fig:concept_visualization}
\end{figure}

\subsubsection{Qualitative analysis.}
Figure~\ref{fig:concept_visualization} visualizes adaptive concept granularity and FNCD-based difficulty. Representative classes are arranged from coarse to fine intra-class concept granularity, while the concepts within each class are ordered from lower to higher FNCD. Instances assigned to the same concept are visually coherent, whereas different concepts exhibit distinct visual patterns. Notably, concept granularity and learning difficulty characterize different properties: a smaller concept count \(K_c\) does not necessarily imply lower difficulty, and a concept with a larger instance count \(n_u\) may still receive a high FNCD score. These observations support the intended frequency normalization of FNCD, which identifies difficulty beyond concept prevalence. Each concept is represented by the two instances nearest to its centroid, avoiding manual selection of favorable examples.

\begin{table}[t]
\centering
\small
\setlength{\tabcolsep}{2.5pt}
\renewcommand{\arraystretch}{1.05}
\resizebox{\columnwidth}{!}{%
\begin{tabular}{@{}lcccc@{}}
\toprule

\multicolumn{5}{c}{\textit{(a) Component ablation}} \\
\cmidrule(lr){1-5}
Variant & $\mathrm{mAP}_{50}$ & CCR & HCAL & $|\mathcal{U}|$ \\
\midrule
Class-Bal & 41.2 & 94.9 & 0.99 & 80 \\
+ Fixed-$K (K=16)$ concepts & 39.7 & 100.0 & 0.93 & 1081\\
+ NPR & 43.0 & 100.0 & 1.01 & 744\\
+ Residual ($D_u=1$) & 46.6 & 100.0 & 1.14 & 744 \\
\textbf{ConCore (ours)} & \textbf{47.8} & \textbf{100.0} & \textbf{1.42} & 744 \\

\midrule
\multicolumn{5}{c}{\textit{(b) Concept granularity}} \\
\cmidrule(lr){1-5}
Method
& $\mathrm{mAP}_{50}$ & CCR & $|\mathcal{U}|$
& Time \\
\midrule
Fixed $K=4$ & 43.2 & 100.0 & 319 & 78\,s \\
Fixed $K=32$ & 41.6 & 98.9 & 1971 & 205\,s \\
Sample-count-based $K$ & 44.5 & 100.0 & 736 & 96\,s \\
HDBSCAN & 40.9 & 100.0 & 521 & 1710\,s \\
KNN-Graph Leiden & 42.0 & 99.9 & 1164 & 980\,s \\
\textbf{NPR}
& \textbf{47.8} & \textbf{100.0}
& 744 & 121\,s \\

\midrule
\multicolumn{5}{c}{\textit{(c) Difficulty estimation}} \\
\cmidrule(lr){1-5}
Concept weight
& $\mathrm{mAP}_{50}$
& HCAL
& \multicolumn{2}{c}{$|\rho_s(\log(n_u+1),D_u)|$} \\
\midrule
Uniform ($D_u=1$) & 46.6 & 1.14 & \multicolumn{2}{c}{--} \\
Inverse frequency & 46.2 & 1.10 & \multicolumn{2}{c}{1.000} \\
Raw miss count ($M_u$) & 45.8 & 1.09 & \multicolumn{2}{c}{0.782} \\
Raw miss rate ($e_u$) & 47.0 & 1.27 & \multicolumn{2}{c}{0.246} \\
Excess miss rate ($[e_u-\hat{p}_u]_+$) & 47.4 & 1.35 & \multicolumn{2}{c}{0.108} \\
\textbf{FNCD}
& \textbf{47.8} & \textbf{1.42}
& \multicolumn{2}{c}{\textbf{0.062}} \\

\bottomrule
\end{tabular}%
}
\caption{Ablation study on COCO at the 10\% budget. CCR is reported as a percentage. $|\mathcal{U}|$ denotes the total number of concepts, and Time denotes concept discovery time. $|\rho_s|$ is the absolute Spearman correlation between the concept weight and log-frequency.}
\label{tab:ablation}
\end{table}

\subsection{Ablation and Analysis}
\subsubsection{Component ablation.}
Table~\ref{tab:ablation} (a) evaluates the main components of ConCore. Fixed-granularity concepts improve CCR from 94.9\% to 100.0\% but reduce $\mathrm{mAP}_{50}$ from 41.2 to 39.7, showing that concept coverage alone is insufficient. NPR-guided granularity raises $\mathrm{mAP}_{50}$ to 43.0, while residual-risk allocation further improves it to 46.6. Incorporating FNCD achieves the best $\mathrm{mAP}_{50}$ of 47.8 and HCAL of 1.42.

\subsubsection{Concept granularity.}
We compare NPR with fixed $K$, sample-count-based $K$, HDBSCAN, and KNN-Graph Leiden in Table~\ref{tab:ablation} (b). A small fixed $K$ under-partitions visually diverse categories, whereas a large fixed $K$ fragments simpler categories and introduces unstable low-support concepts. Density- and graph-based methods avoid a predefined cluster count but produce strongly varying granularities across classes. NPR provides the best trade-off between concept coverage, downstream $\mathrm{mAP}$, and discovery cost while requiring only two global bounds, $k_{\min}$ and $k_{\max}$.

\subsubsection{Difficulty estimation.}
In Table~\ref{tab:ablation} (c) we further replace FNCD with uniform weights, inverse frequency, raw miss count, raw miss rate, and the unstandardized excess miss rate $[e_u-\hat p_u]_+$. Raw counts favor frequent concepts, whereas raw miss rates can overemphasize unreliable low-frequency observations. Modeling the expected miss probability jointly by class and frequency and standardizing the residual by its binomial uncertainty yields the strongest $\mathrm{mAP}$ and hard-concept allocation. Moreover, FNCD exhibits substantially lower correlation with concept frequency than the raw difficulty measures, indicating that it captures residual learning difficulty rather than frequency alone.

\subsubsection{Selection cost.}
Feature extraction, proxy detector inference, and concept discovery are performed once and reused across all budgets and downstream training runs. On COCO, feature extraction and proxy inference require approximately 2.3 GPU-hours, while class-wise PCA, NPR estimation, and concept clustering require 1.5 CPU-hours. The subsequent two-stage image selection takes only 62 seconds per budget. The one-time GPU overhead corresponds to 6.4\% of one full-data training run, excluding proxy training.

We store image--concept incidences sparsely and use inverted lists for local score updates. With $E$ nonzero incidences, $M$ instances, and $|\mathcal{U}|$ concepts, the incidence structure requires $O(N+|\mathcal{U}|+E)$ space and expected $O(M)$ construction time, where $E\leq M$. Greedy score updates have a conservative $O(BE)$ time bound.

\subsection{Generalization and Robustness}
\begin{table}[t]
\centering
\small
\setlength{\tabcolsep}{2.2pt}
\renewcommand{\arraystretch}{1.05}
\begin{tabular}{@{}lcccc@{}}
\toprule
\multicolumn{5}{c}{\textit{(a) Cross-detector transfer}} \\
\cmidrule(lr){1-5}
Subset & YOLO11s & YOLOv8l & FRCNN & Avg. \\
\midrule
Random    & 40.8 & 39.6 & 36.7 & 39.0 \\
Class-Bal. & 41.2 & 48.1 & 38.2 & 42.5 \\
CSOD      & 41.1 & 49.4 & 36.6 & 42.4 \\
OFDS      & 40.0 & 50.9 & 39.4 & 43.4 \\
ClassCore & 43.0 & 52.1 & 40.8 & 45.3 \\
ConCore &\textbf{47.8} & \textbf{54.4} & \textbf{43.7}
& \textbf{48.6}  \\

\midrule
\multicolumn{5}{c}{\textit{(b) Proxy detector robustness}} \\
\cmidrule(lr){1-5}
Proxy detector & $\bar{e}$ & $\bar{\rho}_s$ & $\mathrm{mAP}_{50}$  & Overlap \\
\midrule
YOLO11s & 0.356 & 0.612 & 47.8 & 81.8 \\
YOLOv8l & 0.284 & 0.584 & 47.3 & 69.6 \\
D-FINE  & 0.403 & 0.498 & 46.0 & 64.3 \\

\midrule
\multicolumn{5}{c}{\textit{(c) Representation robustness}} \\
\cmidrule(lr){1-5}
Encoder & ClassCore & ConCore & $\Delta$ & CCR \\
\midrule
CLIP  & \textbf{43.1} & 44.2 & +1.1 & 100.0 \\
SigLIP2 & 37.7 & 41.0 & +3.3 & 100.0 \\
DINOv3  & 43.0 & \textbf{47.8} & +4.8 & 100.0 \\
\bottomrule
\end{tabular}
\caption{Generalization and robustness on COCO at the 10\% budget. FRCNN denotes Faster R-CNN with ResNet50-FPN.}
\label{tab:robustness}
\end{table}

\subsubsection{Cross-detector transfer.}
To test whether ConCore produces reusable rather than architecture-specific subsets, we use the same selected images to train YOLO11s, YOLOv8l, and Faster R-CNN with ResNet-50-FPN. As shown in Table~\ref{tab:robustness}, ConCore consistently outperforms the competing subsets across all downstream architectures. Notably, subsets selected using YOLO11s-based FNCD also improve Faster R-CNN, indicating that the discovered concepts and their relative difficulty capture data properties that transfer beyond the proxy detector.

\subsubsection{Proxy-detector robustness.}
We recompute FNCD using YOLO11s, YOLOv8l, and D-FINE \cite{d-fine} while keeping the concept assignments fixed. Although their absolute miss rates differ, the resulting FNCD rankings remain positively correlated. YOLO11s- and YOLOv8l-based FNCD outperform uniform weighting, while the D-FINE variant remains competitive but slightly lower. The downstream $\mathrm{mAP}_{50}$ varies within only 1.8 points, indicating reasonable robustness to the proxy architecture.

\subsubsection{Representation robustness.}
We further replace DINOv3 with CLIP/SigLIP2 at the 10\% budget. Although absolute performance varies across encoders, difficulty-aware allocation consistently improves upon concept-cover initialization, suggesting that its benefit is not tied to a particular representation.

\section{Conclusion}
We presented ConCore, a concept-aware coreset selection framework that preserves informative intra-class structure for object detection. NPR adapts concept granularity to class-specific feature geometry, while FNCD identifies disproportionately difficult concepts. Concept-cover initialization followed by FNCD-weighted residual-risk reduction bridges object-level concepts and image-level budgets. Experiments across datasets, budgets, and detector architectures demonstrate the effectiveness of ConCore, particularly under limited budgets, highlighting the importance of intra-class concept structure for reusable training-set compression.

\section*{Acknowledgments}
This work was supported in part by the National Natural Science Foundation of China under Grants 62473127 and
62602178, the National Key Research and Development Program of China under Grant 2024YFB3310900, the Hebei Province Yanzhao Huangjintai Talent Gathering Program Backbone Personnel (Postdoctoral Platform) Project under Grant B2025005031, and the China Scholarship Council under Grant 202506700027.

\bibliography{aaai2027}


\end{document}